\documentclass[10pt,final]{ieeeconf}
\usepackage{booktabs,colortbl,tabularx,catchfile,microtype}
\RerunFileCheck{\jobname.aux}{}{Rerun to get cross-references right.}
\definecolor{rubricTint}{rgb}{0.91,0.96,0.95}
\definecolor{aestheticTint}{rgb}{0.91,0.94,0.98}

\title{ScoreLens: Unified Image Scoring via Domain Conditioning}
\addauthor{Haotian Lei}{lei}
\addauthor{RuiZhe Jiang}{jiang}
\addauthor{Kaixuan Wang}{wang}
\addauthor{Yang Weng}{weng}
\addaffiliation{lei}{}{\small\href{mailto:haotianlei05@outlook.com}{\texttt{haotianlei05@outlook.com}}}
\addaffiliation{jiang}{}{\small\href{mailto:jiangruizhe22@mails.ucas.ac.cn}{\texttt{jiangruizhe22@mails.ucas.ac.cn}}}
\addaffiliationbreak{wang}{}{\small\href{mailto:eeentity@hotmail.com}{\texttt{eeentity@hotmail.com}}}
\addaffiliation{weng}{*}{\small\href{mailto:wengyang@scu.edu.cn}{\texttt{wengyang@scu.edu.cn}}}
\firstcolumnfootnote{\textsuperscript{*}Corresponding author.}
\newcommand{\scoreLensCodeURL}{https://github.com/Ray2627/ScoreLens}
\begin{document}
\maketitle
\begin{abstract}
Image scoring predicts how people judge a photograph's aesthetic appeal or technical quality. Ratings from different datasets reflect different criteria, yet training a specialist for each dataset requires a separate set of weights. We introduce ScoreLens, which uses a learned domain prompt at the input of a visual encoder and shares one scoring head across datasets. Built from the visual branch of a pretrained vision-language model, the 357.6M-parameter scorer comes within 0.003 in Spearman rank correlation of the corresponding specialist on each of six benchmarks. A single checkpoint leads on four benchmarks. We develop a domain-conditioned distillation method that transfers six-domain scoring to two lightweight models. The 6.17M-parameter ScoreLens-Edge-T performs on par with separately fine-tuned 8.2B-parameter Q-Align models in mean PLCC across six benchmarks, while the 23.81M-parameter ScoreLens-Edge-S achieves comparable average performance to the 8B-parameter ArtiMuse across three aesthetics benchmarks.\ifdefined\scoreLensCodeURL\space Code will be released at \href{\scoreLensCodeURL}{\nolinkurl{https://github.com/Ray2627/ScoreLens}}.\fi
\end{abstract}


\section{Introduction}

Motion blur in a photograph of a cyclist can obscure detail in the wheels and still convey a sense of speed. The same visual cue can therefore matter differently to image quality assessment (IQA) and image aesthetics assessment (IAA). Even within aesthetics, AVA collects votes on photography challenge entries~\cite{ava}, while Flickr-AES asks crowdworkers to rate Flickr photographs~\cite{flickr}. Pooling ratings makes more training images available, but leaves the criterion behind each score implicit.

Our aim is to keep the accuracy of a specialist for each benchmark while serving them all with a single visual scorer. Models such as Q-Align~\cite{qalign} use verbal rating levels, and PPA~\cite{ppa} describes perceptual attributes with text prompts. When the target dataset is known, a domain identifier provides a simpler cue. ScoreLens uses only the visual encoder of Qwen3-VL~\cite{qwen}. A domain prompt scales and shifts the patch embeddings channel by channel before the first encoder block, and a shared linear head reads out the score.\ifdefined\scoreLensCodeURL\else\space We will release the training and evaluation code.\fi

Our contributions are twofold. First, we introduce ScoreLens, a vision-only scorer that uses domain prompts to accommodate different rating criteria. With a single 357.6M-parameter checkpoint, ScoreLens achieves the highest PLCC and SRCC on four of the six benchmarks in Table~\ref{tab:benchmarks}. When extended to nine domains, ScoreLens also assesses facial attractiveness and image complexity, while mean PLCC and SRCC on the original six domains each drop by less than 0.002. Second, we develop a domain-conditioned distillation method that transfers the teacher's criterion-specific predictions and visual representations to lightweight students, enabling them to switch criteria through prompts. Each student covers all six domains with one checkpoint. The 6.17M-parameter ScoreLens-Edge-T performs on par with separately fine-tuned Q-Align models in mean PLCC, while the 23.81M-parameter ScoreLens-Edge-S achieves comparable average performance to ArtiMuse across the three aesthetics benchmarks.

\newcommand{\benchmarkTableCaption}{Comparison on six image aesthetics and image quality benchmarks. Each cell reports PLCC / SRCC. Bold marks the highest reported value in each metric column. Params. gives the total parameter count per checkpoint.}

\newcommand{\benchmarkTableNotes}{%
  \textit{Ckpts.} counts the checkpoints needed to cover the reported datasets in one run. Baseline scores are taken from the cited papers under their original protocols unless noted. For RvTC, we report the published AVA result and our reproductions on the other five benchmarks. \textsuperscript{\ddag} marks evaluation on a target dataset without fine-tuning on it.}
\begin{table*}[t]
\centering
\caption{\benchmarkTableCaption}
\label{tab:benchmarks}
\footnotesize\setlength{\tabcolsep}{2.45pt}\renewcommand{\arraystretch}{1.23}
\begin{tabularx}{\textwidth}{@{}>{\raggedright\arraybackslash}Xlr*{6}{rr}r@{}}\toprule
&&&\multicolumn{6}{c}{\cellcolor{aestheticTint}\textbf{Image aesthetics assessment}} & \multicolumn{6}{c}{\cellcolor{rubricTint}\textbf{Image quality assessment}} & \\
\cmidrule(lr){4-9}\cmidrule(lr){10-15}
&&&\multicolumn{2}{c}{TAD66K}&\multicolumn{2}{c}{AVA}&\multicolumn{2}{c}{Flickr-AES}&\multicolumn{2}{c}{KonIQ-10k}&\multicolumn{2}{c}{SPAQ}&\multicolumn{2}{c}{KADID-10k}&\\
\cmidrule(lr){4-5}\cmidrule(lr){6-7}\cmidrule(lr){8-9}\cmidrule(lr){10-11}\cmidrule(lr){12-13}\cmidrule(lr){14-15}
Method & Venue & Params. & PLCC & SRCC & PLCC & SRCC & PLCC & SRCC & PLCC & SRCC & PLCC & SRCC & PLCC & SRCC & Ckpts. \\\midrule
Q-Align (separate)~\cite{qalign,artimuse} & ICML~'24 & 8.2B & .531 & .501 & .817 & .822 & .818 & .798 & .941 & .940 & .933 & .930 & .918 & .919 & 6 \\
Q-Align (joint)~\cite{qalign} & ICML~'24 & 8.2B & \multicolumn{2}{c}{--} & .819 & .822 & \multicolumn{2}{c}{--} & .947 & .940 & .933 & .931 & .945 & .945 & 1 \\
ArtiMuse~\cite{artimuse} & CVPR~'26 & 8B & .543 & .510 & .826 & .827 & .837 & .814 & \multicolumn{2}{c}{--} & \multicolumn{2}{c}{--} & \multicolumn{2}{c}{--} & 3 \\
RvTC (Qwen2-VL-2B)~\cite{rvtc} & WACV~'26 & 2.2B & .5507 & .5157 & .842 & .843 & .8349 & .8144 & .9166 & .9090 & .9250 & .9223 & .9306 & .9282 & 6 \\
RED-Aes-7B (AVA)~\cite{redaes} & ECCV~'26 & $\approx$8.3B & .4830 & .4914\textsuperscript{\ddag} & \textbf{.8457} & .8226 & .7028 & .6926\textsuperscript{\ddag} & \multicolumn{2}{c}{--} & \multicolumn{2}{c}{--} & \multicolumn{2}{c}{--} & 1 \\
DeQA-Score~\cite{deqa,qscorer} & CVPR~'25 & 8.2B & \multicolumn{2}{c}{--} & \multicolumn{2}{c}{--} & \multicolumn{2}{c}{--} & .957 & .944 & .938 & .934 & .955 & .953 & 1 \\
Q-Scorer (F-loss)~\cite{qscorer} & AAAI~'26 & $\approx$8.2B & \multicolumn{2}{c}{--} & \multicolumn{2}{c}{--} & \multicolumn{2}{c}{--} & .961 & .951 & .938 & .935 & \textbf{.963} & \textbf{.961} & 1 \\
Charm~\cite{charm} & CVPR~'25 & 21.53M & .488 & .458 & .779 & .777 & \multicolumn{2}{c}{--} & .944 & .930 & .919 & .915 & \multicolumn{2}{c}{--} & 4 \\
SHDIQA~\cite{shdiqa} & CVPR~'25 & 24.2M & \multicolumn{2}{c}{--} & \multicolumn{2}{c}{--} & \multicolumn{2}{c}{--} & .948 & .937 & .934 & .930 & .940 & .937 & 3 \\
FGAesQ~\cite{fgaesq} & CVPR~'26 & 86.3M & .455 & .423\textsuperscript{\ddag} & .781 & .770 & \multicolumn{2}{c}{--} & \multicolumn{2}{c}{--} & \multicolumn{2}{c}{--} & \multicolumn{2}{c}{--} & 1 \\
PPA~\cite{ppa} & CVPR~'26 & $\approx$150M & .525 & .490 & .739 & .737 & \multicolumn{2}{c}{--} & .935 & .918 & .935 & .934 & .924 & .920 & 1 \\
\midrule
\textbf{ScoreLens-Edge-T} & -- & 6.17M & .5439 & .5122 & .7910 & .7902 & .8238 & .7976 & .9494 & .9373 & .9349 & .9309 & .9393 & .9382 & 1 \\
\textbf{ScoreLens-Edge-S} & -- & 23.81M & .5551 & .5226 & .8168 & .8176 & .8346 & .8118 & .9591 & .9477 & .9370 & .9338 & .9535 & .9534 & 1 \\
\rowcolor{rubricTint}
\textbf{ScoreLens} & -- & 357.6M & \textbf{.5590} & \textbf{.5261} & .8434 & \textbf{.8451} & \textbf{.8403} & \textbf{.8185} & \textbf{.9632} & \textbf{.9539} & \textbf{.9397} & \textbf{.9363} & .9536 & .9496 & 1 \\

\bottomrule\end{tabularx}
\par\smallskip\raggedright\footnotesize \benchmarkTableNotes
\end{table*}

\section{Related work}

NIMA learns to predict the distribution of human votes~\cite{nima}, and UNIQUE learns quality preferences from image pairs within a dataset~\cite{unique}. In aesthetics, expert descriptions in ArtiMuse~\cite{artimuse} and edit-induced changes in RED-Aes~\cite{redaes} give information beyond a single rating. Prior work predicts a mean opinion score (MOS) from verbal rating levels~\cite{qalign,deqa} or a learned score token~\cite{qscorer}. ScoreLens and its two lightweight variants predict MOS directly from visual features.

PPA specifies perceptual attributes with text prompts~\cite{ppa}, and UniPercept learns both to score and to describe them~\cite{unipercept}. RvTC+ uses an AVA photograph's challenge title to condition its score~\cite{rvtc}. In ScoreLens one cue is shared by every image from a dataset. As in visual prompt tuning~\cite{vpt}, it enters at the encoder input. Modulating the existing patch embeddings preserves sequence length. We use Perception Encoder~\cite{pe} as the student backbone. A single visual teacher supplies a different target for each scoring domain.

\section{ScoreLens}

\subsection{Unified image scoring with domain prompts}
\label{sec:domain-scoring}

Q-Align~\cite{qalign} demonstrates that a multimodal large language model can combine accuracy and flexibility in image scoring. By switching text prompts, a single model can assess a photograph's aesthetic appeal or technical quality, with competitive results on both tasks. Reading scores from the language decoder, however, requires the entire language branch at inference. In our backbone, \href{https://huggingface.co/Qwen/Qwen3-VL-2B-Instruct}{Qwen3-VL-2B-Instruct}~\cite{qwen}, this branch accounts for about 80.9\% of the parameters. Can the visual branch of a pretrained vision-language model alone match or surpass the scoring accuracy of a full multimodal model while retaining the flexibility to switch criteria through a prompt?

We propose ScoreLens, which encodes each scoring criterion as a learned visual prompt. Our design follows from the observation that the contribution of a visual cue to a score can vary with the criterion. We introduce the prompt as visual features begin to form, so the encoder can combine cues according to the requested criterion. A shared linear head then reads out the score. One 357.6M-parameter checkpoint serves multiple domains, and switching criteria requires only a change of prompt.

We define a scoring domain as a dataset together with its rating criterion. A domain can be more specific than a task. AVA and Flickr-AES both assess aesthetics, yet votes in a photography contest and ratings from crowdworkers may reflect different preferences. Even after rescaling scores to a common range, these preferences can affect the relative order of images.

Let $X$ denote the image, $D$ the scoring domain, and $Y$ the rescaled human mean opinion score. For image $x$ and target domain $d$, we seek the conditional mean $\mu(x,d)=\mathbb E[Y\mid X=x,D=d]$. This formulation also guides the choice of prompt granularity. Let $C=c(D)$ be a coarser tag, for example one distinguishing aesthetics from quality. Write $R^\star(C)$ and $R^\star(D)$ for the minimum expected squared errors given the image and the respective tag. Decomposing the error by conditional expectation gives
\begin{equation}
  R^\star(C)-R^\star(D)
=\mathbb E\!\left[\bigl(\mu(X,D)-\mathbb E[Y\mid X,C]\bigr)^2\right].
  \label{eq:excess-risk}
\end{equation}

For a task tag, the right-hand side measures how much variation in the mean rating the domain explains once the image and task are given. A domain prompt thus provides additional information whenever the expected rating still varies by dataset. Each training image needs only a rating from its own domain. Table~\ref{tab:location} compares joint training with no tag, a task tag, and a domain tag.

A strictly increasing calibration of a common score preserves image order. To express different preferences for the same pair of images, the effect of the criterion on the score must depend on image content. We therefore inject the prompt before the first visual transformer block. Let $h_i(x)$ be the embedding of patch $i$ after adding positional information. Two learned vectors $\gamma_d$ and $\beta_d$ form the prompt for domain $d$ and control channel-wise scaling and shifting, respectively. With feature-wise linear modulation (FiLM)~\cite{film}, the encoder receives
\begin{equation}
  z_i(x,d)=(1+\gamma_d)\odot h_i(x)+\beta_d,\qquad i=1,\ldots,N_x.
  \label{eq:embedding}
\end{equation}

Here $\odot$ denotes elementwise multiplication. All images in a domain share these two vectors, and self-attention computes queries and keys from each image's conditioned embeddings $z_i(x,d)$. The same prompt can therefore change interactions between patches in ways that depend on the image, allowing the criterion to influence the relative order of images. Figure~\ref{fig:intervention} tests this property by changing only the prompt while holding images and weights fixed.

Applying the prompt directly to existing patch embeddings preserves sequence length. We freeze the pretrained weights and share a single set of LoRA parameters~\cite{lora} and a scoring head across domains. Each domain contributes just two $1{,}024$-dimensional vectors, totaling $12{,}288$ parameters for six domains. Adding a pair of vectors to the prompt table lets us jointly train the same architecture on an expanded set of criteria.

We average the spatially merged visual features and use the shared linear head to predict bin probabilities $p_\theta(k\mid x,d)$. Following RvTC~\cite{rvtc}, we use 51 equally spaced bins on a common $[1,10]$ scale. With $b_k$ denoting the bin centers, the predicted score is their expectation $\hat y=\sum_k b_kp_\theta(k\mid x,d)$. For a human mean score $y$ between two centers, linear interpolation gives a soft target $q(y)$ satisfying $\sum_k b_kq_k(y)=y$. The loss for one example is
\begin{equation}
  \mathcal L_{\mathrm{main}}
=-\sum_k q_k(y)\log p_\theta(k\mid x,d)+(\hat y-y)^2.
  \label{eq:loss}
\end{equation}

Interpolation preserves the position of the human mean between adjacent centers, so bin supervision and continuous regression target the same conditional mean.

\subsection{Domain-conditioned distillation for a lightweight scorer}
\label{sec:domain-distillation}

ScoreLens switches rating criteria through domain prompts in a shared visual encoder. To transfer this ability to resource-constrained devices, we propose domain-conditioned distillation. A lightweight student must learn how each criterion weighs visual cues while retaining visual information useful across tasks, all within a limited model capacity.

We build ScoreLens-Edge-T and ScoreLens-Edge-S on PE-Core-T16 and PE-Core-S16~\cite{pe}, respectively. Both students use the domain prompts of Sec.~\ref{sec:domain-scoring}. For an image $x$ from domain $d$, the teacher and student receive the same domain identifier, each with a prompt matched to its encoder width. This ensures that both models score the image under the same criterion.

For a batch $\mathcal B=\{(x_i,d_i)\}_{i=1}^{B}$, let $\hat y_i^M=f_M(x_i,d_i)$ and $g_i^M=g_M(x_i,d_i)$ denote the predicted score and the whole-image feature supplied to the scoring head of model $M\in\{T,S\}$, where $T$ is the frozen teacher and $S$ the trainable student. We first train the student to predict the teacher's mean score for the corresponding domain by minimizing
\begin{equation}
\mathcal L_{\mathrm{score}}
=\frac{1}{B}\sum_{i=1}^{B}\bigl(\hat y_i^S-\hat y_i^T\bigr)^2.
  \label{eq:score}
\end{equation}

Two photographs can earn similar aesthetic scores for different reasons. One may stand out for its composition and the other for its use of color. The scalar score alone reveals little about how the teacher combines these cues. We therefore also supervise the student with the visual representation the teacher forms under the specified criterion.

A cue that contributes little to one criterion may be decisive for another. Yet each training image typically carries ratings only for its own domain. These ratings provide little direct supervision for retaining cues relevant to other criteria, a particular concern for a student with limited capacity.

We give the same student representation two complementary targets. The teacher feature $g_T(x,d)$ conveys how the teacher represents the image under the requested criterion. The feature $g_0(x)$ from a frozen copy of the student's pretrained encoder provides a common visual reference across domains. We aim to recover both feature directions from the student representation,
\begin{equation}
\begin{aligned}
\mathcal N\bigl(P_T(g_S(x,d))\bigr)
&\approx \mathcal N\bigl(g_T(x,d)-\bar g_T\bigr),\\
\mathcal N\bigl(P_0(g_S(x,d))\bigr)
&\approx \mathcal N\bigl(g_0(x)-\bar g_0\bigr),
\end{aligned}
  \label{eq:readouts}
\end{equation}
where $\mathcal N(v)=v/\|v\|_2$ normalizes a feature vector, $\bar g_T$ and $\bar g_0$ are the respective feature means of the two frozen encoders over the training set, and $P_T$ and $P_0$ are independent trainable linear projections.

For a fixed image, the teacher's target can change with the rating criterion, while the pretrained reference remains fixed. The two projections allow the student to reorganize its features in response to the domain prompt while keeping general visual information accessible through $P_0$. A single encoder can thus represent both criterion-specific and shared visual cues.

We use cosine distance to optimize the two objectives,
\begin{equation}
\begin{aligned}
\mathcal L_{\mathrm{feat}}
&=\frac{1}{B}\sum_{i=1}^{B}
\left[1-\cos\!\left(P_T(g_i^S),\,g_i^T-\bar g_T\right)\right],\\
\mathcal L_{\mathrm{pres}}
&=\frac{1}{B}\sum_{i=1}^{B}
\left[1-\cos\!\left(P_0(g_i^S),\,g_0(x_i)-\bar g_0\right)\right].
\end{aligned}
  \label{eq:feature-targets}
\end{equation}

The full training objective for the student is
\begin{equation}
\mathcal L_{\mathrm{edge}}=1.5\,\mathcal L_{\mathrm{score}}
+\mathcal L_{\mathrm{feat}}+\mathcal L_{\mathrm{pres}}.
  \label{eq:edge}
\end{equation}

After distillation, we discard the teacher, the frozen pretrained encoder, and both projections. The scoring head reads directly from the student's whole-image feature. Edge-T and Edge-S each cover all six domains with a single checkpoint. Of their 6.17M and 23.81M parameters, respectively, only 2,304 and 4,608 are domain-specific. Switching prompts lets users apply the same rating criteria as with the teacher.

\section{Experiments}

\subsection{Experimental setup}

We evaluate aesthetics on TAD66K, AVA, and Flickr-AES~\cite{tad,ava,flickr} and quality on KonIQ-10k, SPAQ, and KADID-10k~\cite{koniq,spaq,kadid}. In Table~\ref{tab:benchmarks}, we use the published test splits for IAA and the test splits shared by DeQA-Score and Q-Scorer for all three IQA benchmarks.

We train ScoreLens on the pooled data for two epochs with AdamW and an effective batch size of 16. Learning rates are $5\times10^{-5}$ for rank-64 LoRA adapters and domain embeddings and $10^{-3}$ for the scoring head. Of 357.6M parameters, 26.2M are trainable. We distill both ScoreLens-Edge models for eight epochs, resizing images to a budget of $448^2$ pixels while preserving their aspect ratios. We report final-epoch Pearson (PLCC) and Spearman (SRCC) correlations. In Table~\ref{tab:benchmarks}, we report means over three seeds for each of our three models.

\subsection{Comparison with published methods}

With a single checkpoint, ScoreLens ranks first in 9 of the 12 comparisons in Table~\ref{tab:benchmarks}. It achieves the highest PLCC and SRCC on TAD66K, Flickr-AES, KonIQ-10k, and SPAQ and the highest SRCC on AVA.

ScoreLens-Edge-T achieves a mean PLCC of 0.8304 across the six benchmarks, compared with 0.8263 for separately fine-tuned Q-Align models. Excluding KADID-10k, where Q-Align uses a different test split, the respective means are 0.8086 and 0.8080. On these five benchmarks, Edge-S exceeds Q-Align by 0.0125 in mean PLCC and 0.0085 in mean SRCC.

Across the three aesthetics benchmarks, Edge-S achieves a mean PLCC of 0.7355 and a mean SRCC of 0.7174, on par with ArtiMuse (0.7353 and 0.7170). ArtiMuse is pretrained on additional aesthetics data that include expert annotations and fine-tuned separately on each of the three datasets~\cite{artimuse}. Edge-S uses a single checkpoint for both aesthetics and quality assessment.

\begin{table}[!ht]
\caption{Six-domain joint training and its single-dataset specialists. Entries are mean SRCC over three seeds. Bold marks the best result per row.}
\label{tab:matched}\centering\footnotesize
\begin{tabular*}{\columnwidth}{@{\extracolsep{\fill}}lrrr@{}}\toprule
& & \multicolumn{2}{c}{Joint training} \\
\cmidrule(lr){3-4}
Dataset & Specialist & No prompt & ScoreLens \\\midrule
TAD66K & \textbf{0.5264} & 0.5196 & 0.5261 \\
AVA & \textbf{0.8473} & 0.8424 & 0.8451 \\
Flickr-AES & \textbf{0.8187} & 0.8099 & 0.8185 \\
KonIQ-10k & \textbf{0.9543} & 0.9514 & 0.9539 \\
SPAQ & 0.9344 & 0.9349 & \textbf{0.9363} \\
KADID-10k & \textbf{0.9510} & 0.9501 & 0.9496 \\
\midrule
Mean & \textbf{0.8387} & 0.8347 & 0.8383 \\

\bottomrule\end{tabular*}
\end{table}

\subsection{How much does the domain tag contribute?}

All models use the same pretrained backbone, head architecture, and number of passes over each dataset. The six specialists average 0.8387 SRCC. Simply pooling the data lowers this to 0.8347. Domain prompts bring the mean back to 0.8383, just 0.0004 below the specialists (Table~\ref{tab:matched}). The gain is larger for the lightweight model. Under the same human supervision, domain prompts raise the mean SRCC of ScoreLens-Edge-S from 0.7275 to 0.7735 and improve both metrics on all six benchmarks (Table~\ref{tab:edge}).

ScoreLens comes within 0.0023 SRCC of the corresponding specialist on all six benchmarks. On TAD66K and Flickr-AES, domain prompts narrow the gap from 0.0069 to 0.0004 and from 0.0088 to 0.0002, respectively.

Domain prompts benefit aesthetics more than quality. Relative to joint training without prompts, mean SRCC rises by 0.0059 for aesthetics and 0.0012 for quality. Flickr-AES gains the most, with a mean increase of 0.0086 SRCC (paired bootstrap 95\% interval $[0.0050,0.0126]$).

\begin{table}[!ht]
\caption{Prompt granularity and modulation. Extra parameters are relative to joint training without prompts. IAA, IQA, and All report mean SRCC over the corresponding datasets for seed 42.}
\label{tab:location}\centering\footnotesize
\setlength{\tabcolsep}{2pt}
\begin{tabular*}{\columnwidth}{@{\extracolsep{\fill}}lrrrr@{}}\toprule
Conditioning & Extra params. & IAA & IQA & All \\\midrule
None & 0 & 0.7246 & 0.9458 & 0.8352 \\
Task (scale + shift) & 4,096 & 0.7252 & 0.9483 & 0.8368 \\
Domain (shift only) & 6,144 & 0.7295 & 0.9471 & 0.8383 \\
Domain (scale only) & 6,144 & 0.7293 & 0.9474 & 0.8384 \\
Domain (scale + shift) & 12,288 & 0.7311 & 0.9473 & 0.8392 \\

\bottomrule\end{tabular*}
\end{table}

Replacing the two task prompts with dataset-specific prompts raises mean SRCC for aesthetics from 0.7252 to 0.7311 and changes it from 0.9483 to 0.9473 for quality. For seed 42, all three domain prompt variants yield higher six-domain mean SRCC than task prompts (Table~\ref{tab:location}). Combining scaling and shifting gives the highest mean SRCC in this comparison (0.8392).

\begin{figure}[!htb]
\centering
\includegraphics[width=.90\columnwidth]{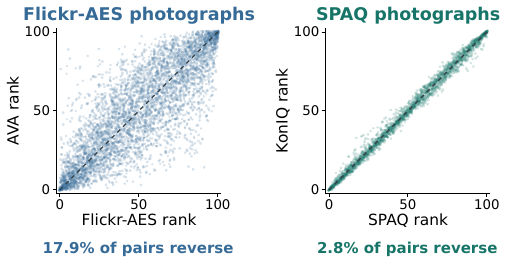}\par\smallskip
\includegraphics[width=\columnwidth]{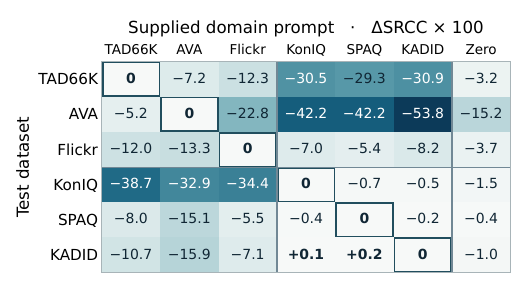}
\caption{Aesthetic tags change image order more often than quality tags. In the upper plots, each point gives a photograph's percentile rank under two tags. Below, cells give the change in SRCC relative to the native tag, multiplied by 100. Zero disables both scaling and shifting at inference. All panels use the same seed-42 checkpoint.}
\label{fig:intervention}
\end{figure}

\newcommand{\edgeTableCaption}{Stepwise ablation of ScoreLens-Edge-S. All runs preserve image aspect ratios and train for eight epochs (seed 42). Dataset columns report SRCC. The last two columns give unweighted means across all six domains.}
\begin{table*}[t]
\centering
\caption{\edgeTableCaption}
\label{tab:edge}
\footnotesize
\setlength{\tabcolsep}{2.0pt}
\renewcommand{\arraystretch}{1.14}
\begin{tabular*}{\textwidth}{@{\extracolsep{\fill}}lcccrrrrrrrr@{}}
\toprule
&&&& \multicolumn{3}{c}{Image aesthetics (SRCC)} & \multicolumn{3}{c}{Image quality (SRCC)} & \multicolumn{2}{c}{Six-domain mean} \\
\cmidrule(lr){5-7}\cmidrule(lr){8-10}\cmidrule(lr){11-12}
Score target & Domain prompt & Feature & Preservation & TAD66K & AVA & Flickr-AES & KonIQ-10k & SPAQ & KADID-10k & PLCC & SRCC \\
\midrule
Human MOS & -- & -- & -- & 0.4071 & 0.6992 & 0.7073 & 0.8244 & 0.9024 & 0.8246 & 0.7389 & 0.7275 \\
Human MOS & Yes & -- & -- & 0.4220 & 0.7144 & 0.7449 & 0.9121 & 0.9210 & 0.9269 & 0.7876 & 0.7735 \\
\midrule
Teacher & Yes & -- & -- & 0.5069 & 0.7801 & 0.7963 & 0.9360 & 0.9314 & 0.9385 & 0.8249 & 0.8149 \\
Teacher & Yes & Yes & -- & 0.5187 & 0.8021 & 0.8049 & 0.9442 & \textbf{0.9337} & 0.9477 & 0.8333 & 0.8252 \\
Teacher & Yes & Yes & Yes & \textbf{0.5222} & \textbf{0.8171} & \textbf{0.8125} & \textbf{0.9477} & 0.9334 & \textbf{0.9530} & \textbf{0.8428} & \textbf{0.8310} \\
\bottomrule
\end{tabular*}
\end{table*}

To test whether the prompt can change image rankings, we switch the tag at inference while holding images and weights fixed (Fig.~\ref{fig:intervention}). Switching from the Flickr-AES tag to the AVA tag reverses the order of 17.9\% of image pairs on Flickr-AES. Switching from SPAQ to KonIQ reverses 2.8\% on SPAQ. Across within-task substitutions, the corresponding averages are 18.2\% for aesthetics and 3.0\% for quality. On AVA, using the Flickr-AES tag lowers agreement with human ratings from 0.845 to 0.617 SRCC.

\subsection{Distillation results for ScoreLens-Edge}

With domain prompts in place, full distillation further improves the six-domain mean SRCC of Edge-S by 0.0574 (Table~\ref{tab:edge}). The largest gain comes from score supervision. Replacing human MOS with the teacher's predicted mean scores raises mean SRCC from 0.7735 to 0.8149. Adding teacher feature supervision brings it to 0.8252, and preserving pretrained features raises it to 0.8310.

Aesthetics benefits more from teacher supervision. Compared with the student trained on human MOS with domain prompts, full distillation raises mean SRCC by 0.0902 on the three aesthetics datasets and by 0.0247 on the three quality datasets.

\subsection{From six scoring domains to nine}

The original six benchmarks cover image aesthetics and quality. We add three datasets to test whether one visual encoder and scoring head can learn new rating criteria while maintaining accuracy on the original six. Two datasets assess facial attractiveness across different ranges of pose and expression. The third introduces a new scoring target, the perceived visual complexity of an image.

SCUT-FBP5500~\cite{scutfbp} contains 5,500 frontal face photographs with neutral expressions. Each face receives attractiveness ratings from multiple annotators, providing a benchmark with relatively consistent pose and expression.

MEBeauty~\cite{mebeauty} includes faces from multiple ethnic groups photographed in unconstrained settings, with a wider range of poses and expressions. Volunteers also rate facial attractiveness, extending the evaluation to conditions more typical of everyday photographs.

IC9600~\cite{ic9600} contains 9,600 images spanning real-world scenes, architecture, paintings, and abstract images. Multiple annotators rate the visual complexity of each image, and their average rating serves as the image-level target.

We train ScoreLens jointly on all nine datasets and use it to distill Edge-T and Edge-S. ScoreLens adds one pair of 1,024-dimensional prompt vectors per new domain, for a total of 6,144 additional parameters. Each model shares a single scoring head across all nine domains.

\begin{table}[!htb]
\centering
\caption{Nine-domain results (PLCC / SRCC). IAA + IQA (Avg.) is the unweighted mean across the original six benchmarks. We use seed 42 for all three models in this comparison. Bold marks the highest value for each metric. To match the test split, we use the FPEM results reproduced by the MEBeauty dataset author~\cite{mebeauty-benchmark}.}
\label{tab:expansion}
\footnotesize
\setlength{\tabcolsep}{1.8pt}
\renewcommand{\arraystretch}{1.18}
\resizebox{\columnwidth}{!}{%
\begin{tabular}{@{}l*{2}{>{\centering\arraybackslash}p{30pt}}*{2}{>{\centering\arraybackslash}p{26pt}}cccc@{}}
\toprule
& \multicolumn{2}{c}{IAA + IQA (Avg.)} & \multicolumn{2}{c}{SCUT-FBP5500} & \multicolumn{2}{c}{MEBeauty} & \multicolumn{2}{c}{IC9600} \\
\cmidrule(lr){2-3}\cmidrule(lr){4-5}\cmidrule(lr){6-7}\cmidrule(l){8-9}
Method & PLCC & SRCC & PLCC & SRCC & PLCC & SRCC & PLCC & SRCC \\
\midrule
FPEM~\cite{fpem} & \multicolumn{2}{c}{---} & .932 & .930 & .7262 & .7165 & \multicolumn{2}{c}{---} \\
D2S-R50~\cite{d2s} & \multicolumn{2}{c}{---} & \multicolumn{2}{c}{---} & \multicolumn{2}{c}{---} & .9576 & .9541 \\
\midrule
ScoreLens-Edge-T & .8271 & .8146 & .9096 & .8907 & .7909 & .7908 & .9590 & .9570 \\
ScoreLens-Edge-S & .8409 & .8293 & .9276 & .9130 & .8112 & .8061 & .9601 & .9570 \\
\rowcolor{rubricTint}
\textbf{ScoreLens} & \textbf{.8489} & \textbf{.8376} & \textbf{.9548} & \textbf{.9462} & \textbf{.8525} & \textbf{.8474} & \textbf{.9605} & \textbf{.9579} \\
\bottomrule
\end{tabular}}
\end{table}

ScoreLens outperforms the corresponding specialists in both PLCC and SRCC on all three additional benchmarks (Table~\ref{tab:expansion}). Performance on the original six benchmarks remains largely unchanged. Mean PLCC and SRCC drop by 0.0017 and 0.0016, respectively, for ScoreLens and by less than 0.004 each for both students.

\newcommand{\scoreLensConclusion}{%
With domain conditioning at the input and one shared scoring head, the 357.6M-parameter ScoreLens serves all six benchmarks with a single checkpoint. It leads in nine of the twelve PLCC and SRCC comparisons in Table~\ref{tab:benchmarks}. On every benchmark, its SRCC is close to that of a specialist trained with the same backbone. The same architecture extends to nine domains, including facial attractiveness and image complexity. This expansion reduces mean PLCC and SRCC across the original six benchmarks by less than 0.002 each. Our domain-conditioned distillation method transfers six-domain scoring to lightweight models. The 6.17M-parameter ScoreLens-Edge-T performs on par with separately fine-tuned 8.2B-parameter Q-Align models in mean PLCC, while the 23.81M-parameter ScoreLens-Edge-S achieves comparable average performance to the 8B-parameter ArtiMuse across the three aesthetics benchmarks.
}

\begin{samepage}
\section{Conclusion}
\scoreLensConclusion\par
\end{samepage}

\IEEEtriggeratref{21}
\bibliographystyle{IEEEtran}
\bibliography{core,comparison}
\end{document}